\documentclass{article}

\usepackage{arxiv}
\usepackage{etoolbox}
\makeatletter
\patchcmd{\@maketitle}{\vskip 0.4in \@minus 0.1in \center{\today}   \vskip 0.2in}{\vskip 0.2in}{}{}
\makeatother

\usepackage[utf8]{inputenc}
\usepackage[T1]{fontenc}
\usepackage{xcolor}
\definecolor{darkblue}{HTML}{1B4F8A}
\definecolor{noticetext}{HTML}{3B526E}

\usepackage[colorlinks=true,linkcolor=darkblue,citecolor=darkblue,urlcolor=darkblue]{hyperref}
\usepackage{url}
\usepackage{amsmath,amssymb,amsfonts}
\usepackage{graphicx}
\usepackage{booktabs}
\usepackage{multirow}
\usepackage{microtype}
\usepackage[numbers]{natbib}

\newtheorem{definition}{Definition}
\newtheorem{proposition}{Proposition}

\title{Group Advantage-Invariance Policy Optimization}

\author{
  Hao Li \quad Tianliang Lv \quad Xinran He \quad Zhengkun Zhang \quad Gangqiang Hu \quad Dai Dai \quad Ju Huo\textsuperscript{*} \\[0.3em]
  ERNIE Team, Baidu
}

\begin{document}
\maketitle
\begingroup
\begin{NoHyper}%
\renewcommand\thefootnote{}%
\makeatletter\long\def\@makefntext#1{\noindent #1}\makeatother
\footnotetext{\textsuperscript{*}Corresponding author. Contact email: \texttt{haoli47@outlook.com}}%
\end{NoHyper}%
\endgroup

\vspace{-1em}
{\centering\small\color{noticetext}\textit{\textbf{Work in progress:} this draft shares preliminary insights;\\ contents are actively evolving and subject to revision.}\par}
\vspace{1.5em}

\begin{abstract}
Reinforcement learning with verifiable rewards (RLVR) has driven strong gains on tasks with deterministic verifiers or rule-based rubrics, yet optimizing verifiable rewards alone often degrades overall user experience (UX) and conversational naturalness. Since qualities like UX cannot be measured by discrete rubrics, they are typically modeled with continuous scores from a preference reward model (PRM). Combining discrete and continuous rewards is therefore essential in post-training, but symmetric reward aggregation often allows preference signals to interfere with verifier learning. We show that beyond variance imbalance under direct reward summation, even independently normalized rewards suffer from rollout-level sign inversions---an effect that intensifies as rising pass rates shrink positive verifier advantages during training. We propose \textbf{Group Advantage-Invariance Policy Optimization} (\textbf{GAIPO}), a hierarchical credit-assignment algorithm where the primary discrete verifier determines the update sign while the continuous preference reward scales advantage magnitude without reversing that sign. Instantiated across coupled additive, decoupled, and soft bounded settings on GLM-4.5-Air and Qwen3-32B, GAIPO prevents rollout-level sign inversions, substantially mitigates verifier suppression, and consistently improves both verifiable accuracy and pairwise UX win rates across five controlled instruction-following benchmarks.
\end{abstract}


\vspace{6.5em}
\noindent\begin{minipage}{\textwidth}
  \centering
  \makeatletter\def\@captype{figure}\makeatother
  \includegraphics[width=0.93\textwidth]{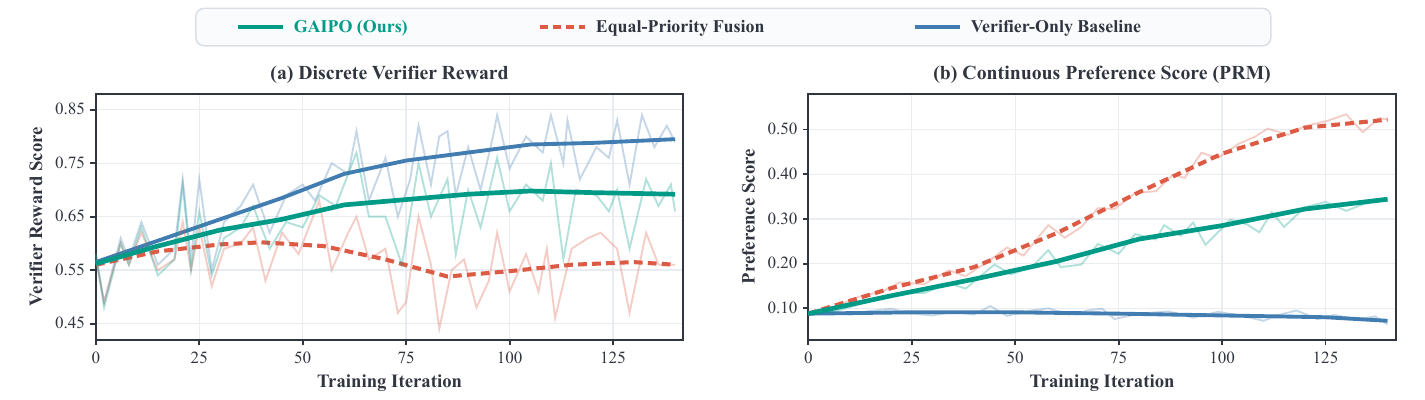}
  \caption{RL training reward curves on mixed-reward alignment comparing \emph{Verifier-Only Baseline} (GRPO), \emph{Equal-Priority Fusion} (GDPO), and \textbf{GAIPO} (\emph{GAIPO-Decoupled + SC}), showing per-iteration batch averages (thin) and smoothed trends (bold). \textbf{(a)} Symmetric aggregation suppresses discrete verifier progress, whereas \textbf{GAIPO} maintains strong discrete reward growth. \textbf{(b)} Training with the discrete verifier alone yields flat preference scores, whereas GAIPO achieves steady PRM gains.}
  \label{fig:framework}
\end{minipage}
\clearpage

\section{Introduction}
Reinforcement learning with verifiable rewards (RLVR) has emerged as a central paradigm for large language model (LLM) post-training, driving substantial advances in mathematical reasoning, code generation, and rubric-based instruction following \cite{shao2024deepseekmath,guo2025deepseek,zheng2025groupsequencepolicyoptimization,li2026rlvr}. Group-based algorithms such as Group Relative Policy Optimization (GRPO) \cite{shao2024deepseekmath} and related value-free estimators \cite{ahmadian2024back,yu2026dapo} estimate advantages by comparing rewards across multiple responses sampled for the same prompt, enabling scalable policy optimization without maintaining a separate value model.

In real-world applications, however, satisfying verifiable requirements alone is rarely sufficient for producing high-quality responses. A model may strictly follow all explicit rules yet generate outputs that are rigid, overly brief, or unnatural, so optimizing verifiable rewards alone often improves instruction-following accuracy at the expense of human preference. Because qualities such as user experience (UX), helpfulness, and conversational tone cannot be measured by discrete rubrics, they are typically modeled with continuous scores from a learned preference reward model (PRM) \cite{ouyang2022training}. Practical post-training therefore requires combining a discrete verifiable reward $r_v$ for objective task requirements with a continuous preference reward $r_p$ for overall response quality.

A central question is: \textbf{how can continuous preference supervision be incorporated into group-relative RL while preserving the learning signal induced by the primary verifier?} In most applications, verifiable correctness takes priority over subjective style: a more fluent response should not be reinforced if it violates an explicit instruction. Conventional symmetric aggregation fails to encode this hierarchy. As shown in Figure~\ref{fig:framework}, jointly optimizing $r_v$ and $r_p$ under equal-weight fusion produces rapid gains in preference scores while substantially slowing progress on the discrete verifier. Moreover, simply reducing the scalar weight on $r_p$ does not resolve this tension: as policy accuracy improves during training, rising within-group pass rates shrink the positive normalized advantages of correct responses, making static weights increasingly vulnerable to preference-driven interference in later training stages.

We identify two distinct mechanisms behind this optimization conflict. First, under direct reward summation in GRPO, discrete verifiers frequently assign identical scores to multiple rollouts within a group, whereas continuous preference rewards can retain substantial variation even among responses sharing the same verifier outcome; whenever within-group preference variance is large relative to verifier variance, preference fluctuations dominate advantage estimation (\emph{variance dominance}). Second, normalizing each reward channel independently, as in GDPO \cite{liu2026gdpo}, removes raw scale imbalance but leaves a deeper rollout-level conflict unresolved: even when two rewards have identical normalized variance, an opposing preference advantage whose magnitude exceeds a small verifier advantage reverses the verifier-induced sign (\emph{sign inversion}). Such sign inversions penalize valid responses with below-average style and reinforce fluent responses that violate explicit constraints.

Motivated by this analysis, we propose \textbf{Group Advantage-Invariance Policy Optimization} (\textbf{GAIPO}), which formulates heterogeneous reward fusion as a hierarchical credit-assignment problem. GAIPO follows a clear principle: \emph{the primary discrete verifier determines the update sign, while the continuous preference reward scales advantage magnitude without inverting that sign}. Concretely, GAIPO constrains the final advantage $A_i$ of each rollout to satisfy $\hat{A}_i^{(v)} A_i \ge 0$, preventing auxiliary preference signals from reversing nonzero verifier-induced update directions. Unlike concurrent priority-aware methods designed around binary verifiers or pre-centering attenuation \cite{seth2026sign,yuan2026priority}, GAIPO supports general multi-level discrete rubrics, preserves zero-masking across batch-wise normalization, pairs group min-max preference scaling with both coupled (\emph{GAIPO-Add}) and decoupled (\emph{GAIPO-Decoupled}) estimators, and introduces a soft $\beta$-bounded variant for full rollout utilization. Controlled experiments on GLM-4.5-Air and Qwen3-32B demonstrate that GAIPO substantially mitigates verifiable reward suppression while consistently improving both objective instruction-following accuracy and pairwise UX win rates over verifier-only and equal-priority baselines.

\section{Preliminaries}
\label{sec:preliminaries}

\paragraph{Notation}
Let $\pi_\theta$ denote an autoregressive language model parameterized by $\theta$, and let $\mathcal{D}$ denote a prompt dataset. Given a prompt $x \in \mathcal{D}$, the policy generates a response $y = (y_1, \dots, y_{|y|})$ with probability $\pi_\theta(y \mid x) = \prod_{t=1}^{|y|} \pi_\theta(y_t \mid x, y_{<t})$, where $|y|$ is the token length. In mixed discrete--continuous post-training, each query--response pair $(x, y)$ is evaluated by a primary discrete verifier $r_v(x, y) \in [0, 1]$ (taking binary values in $\{0, 1\}$ or fractional rubric scores \cite{li2026rlvr}) and an auxiliary continuous preference reward model (PRM) producing a real-valued score $r_p(x, y) \in \mathbb{R}$.

\paragraph{Group Relative Policy Optimization (GRPO)}
To avoid the memory and estimation overhead of a separate value network in PPO \cite{schulman2017proximal}, GRPO \cite{shao2024deepseekmath} samples a group of $G$ responses $\{y_1, \dots, y_G\} \sim \pi_{\theta_{\text{old}}}(\cdot \mid x)$ from the behavior policy $\pi_{\theta_{\text{old}}}$ and optimizes the clipped surrogate objective (omitting KL regularization for brevity):
\begin{equation}
  \mathcal{J}_{\mathrm{GRPO}}(\theta) = \mathbb{E}_{x \sim \mathcal{D},\, \{y_i\}_{i=1}^G \sim \pi_{\theta_{\text{old}}}(\cdot \mid x)} \left[ \frac{1}{G} \sum_{i=1}^G \frac{1}{|y_i|} \sum_{t=1}^{|y_i|} \min\!\left( w_{i,t}(\theta) A_i,\; \mathrm{clip}\!\left(w_{i,t}(\theta), 1 - \epsilon, 1 + \epsilon\right) A_i \right) \right],
  \label{eq:grpo_obj}
\end{equation}
where $w_{i,t}(\theta) = \frac{\pi_\theta(y_{i,t} \mid x, y_{i,<t})}{\pi_{\theta_{\text{old}}}(y_{i,t} \mid x, y_{i,<t})}$ is the token-level importance ratio, $\epsilon > 0$ is the clipping threshold, and $A_i$ is the sequence-level group-relative advantage shared across all tokens in $y_i$. For a single scalar reward $r_i = r(x, y_i)$, GRPO computes $A_i$ via group standardization:
\begin{equation}
  \hat{A}_i = \frac{r_i - \mu_r}{\sigma_r + \varepsilon}, \qquad \mu_r = \frac{1}{G}\sum_{j=1}^G r_j, \qquad \sigma_r = \sqrt{\frac{1}{G}\sum_{j=1}^G (r_j - \mu_r)^2},
  \label{eq:grpo_adv}
\end{equation}
where $\varepsilon > 0$ is a small constant for numerical stability. When $K$ reward signals $\{r_{i,1}, \dots, r_{i,K}\}$ are present, standard multi-reward GRPO applies Eq.~\eqref{eq:grpo_adv} directly to the weighted scalar sum $r_i = \sum_{k=1}^K w_k r_{i,k}$ with weights $w_k > 0$.

\paragraph{Decoupled Multi-Reward Normalization (GDPO)}
Because summing rewards prior to normalization can compress distinct multi-reward combinations into identical scalar totals, Group reward-Decoupled Normalization Policy Optimization (GDPO) \cite{liu2026gdpo} normalizes each reward channel independently within each group before weighted aggregation and batch-wise normalization ($\mathrm{BN}$):
\begin{equation}
  \hat{A}_i^{(k)} = \frac{r_{i,k} - \mu_k}{\sigma_k + \varepsilon}, \qquad \tilde{A}_i^{\mathrm{GDPO}} = \sum_{k=1}^K w_k \hat{A}_i^{(k)}, \qquad A_i^{\mathrm{GDPO}} = \mathrm{BN}\!\left(\tilde{A}_i^{\mathrm{GDPO}}\right),
  \label{eq:gdpo}
\end{equation}
where $\mu_k$ and $\sigma_k$ denote the within-group mean and standard deviation of reward $k$, and $\mathrm{BN}(\cdot)$ standardizes the aggregated advantages across all rollouts in the training batch to maintain a stable update scale.

\section{Methodology}
\label{sec:method}

\subsection{Motivation}
\label{sec:motivation}
Combining a discrete verifier $r_{i,v}$ with a continuous preference reward $r_{i,p}$ exposes two distinct failure modes under symmetric aggregation. First, under direct summation ($r_i = w_v r_{i,v} + w_p r_{i,p}$), discrete verifiers frequently produce tied scores across rollouts whereas continuous PRMs assign distinct values even among responses with identical verifier outcomes \cite{singhal2023long}; in our alignment runs, within-group min-max PRM spread ($\bar{\sigma}_{\mathrm{mm}} = 0.3195$) is more than twice that of the verifier ($\bar{\sigma}_v = 0.1539$), causing preference fluctuations to dominate $\sigma_r$ (\emph{variance dominance}), whereas sigmoid squashing collapses spread ($\bar{\sigma}_{\mathrm{sig}} = 0.0246$). Second, rescaling each channel to unit variance as in GDPO (Eq.~\ref{eq:gdpo}) removes scale imbalance but still suffers from rollout-level \emph{sign inversion}: whenever $\hat{A}_i^{(v)} \hat{A}_i^{(p)} < 0$ and $|w_p \hat{A}_i^{(p)}| > |w_v \hat{A}_i^{(v)}|$, the aggregated advantage reverses the verifier sign, penalizing valid plain responses and reinforcing fluent constraint violations.

Assigning a small static weight $\lambda \ll 1$ to preference scores does not resolve this conflict because normalized verifier margins shrink dynamically as training progresses. For a binary verifier $r_{i,v} \in \{0, 1\}$ with group pass rate $p \in (0, 1)$, mean $\mu_v = p$, and standard deviation $\sigma_v = \sqrt{p(1-p)}$, Eq.~\eqref{eq:grpo_adv} yields (neglecting $\varepsilon$):
\begin{equation}
  \hat{A}_i^{(v)} = +\sqrt{\frac{1-p}{p}} \quad (r_{i,v} = 1), \qquad\qquad \hat{A}_i^{(v)} = -\sqrt{\frac{p}{1-p}} \quad (r_{i,v} = 0).
  \label{eq:pass_rate_margin}
\end{equation}
As policy pass rate $p$ rises from $0.25$ to $0.90$ over training, the positive verifier advantage on correct rollouts drops from $+1.73$ to $+0.33$ while unit-variance preference variations remain $\mathcal{O}(1)$. Under $\hat{A}_i^{(v)} + \lambda \hat{A}_i^{(p)}$, sign inversions on valid responses occur whenever $\hat{A}_i^{(p)} < -\frac{1}{\lambda}\sqrt{(1-p)/p}$, explaining why equal-weight fusion stalls mid-training in Figure~\ref{fig:framework} (accompanied by policy entropy rebounding from $0.71$ to $0.86$ despite stable gradient norms), whereas any fixed $\lambda$ small enough to protect high-$p$ groups renders preference supervision negligible at moderate $p$.

\subsection{GAIPO}
\begin{figure}[t]
  \centering
  \includegraphics[width=\textwidth]{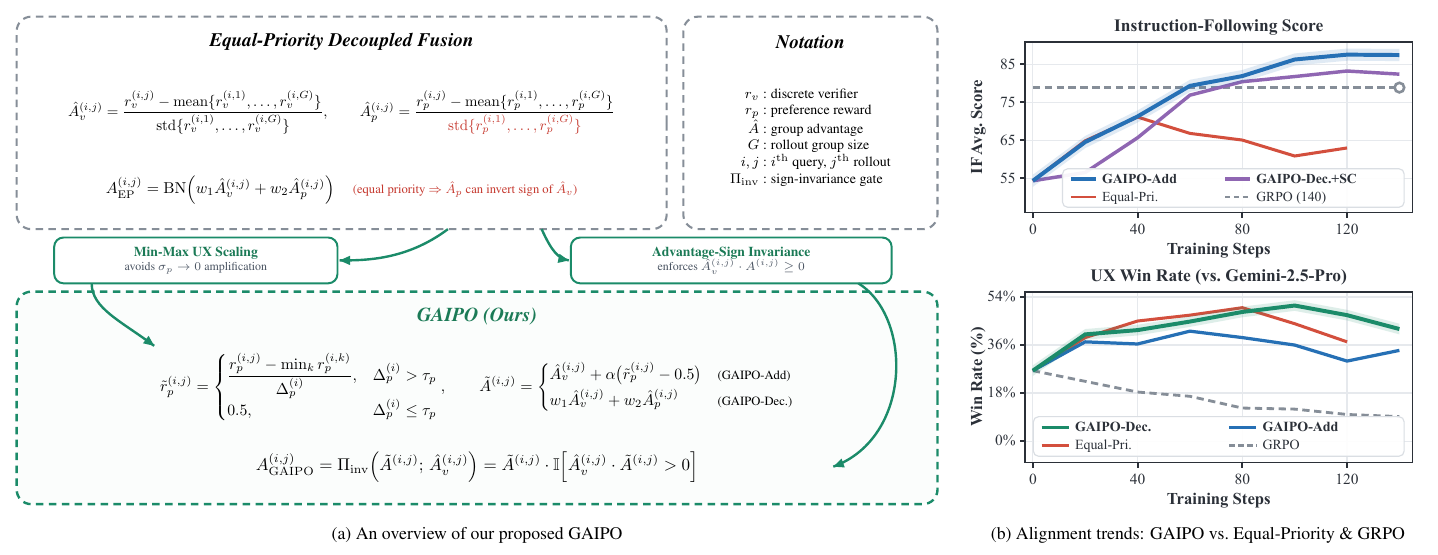}
  \caption{\textbf{(a)} Overview of \textbf{GAIPO}, comparing unconstrained equal-priority decoupled fusion against GAIPO's min-max preference scaling and advantage-sign invariance gate ($\Pi_{\mathrm{inv}}$) across additive (\emph{GAIPO-Add}) and decoupled (\emph{GAIPO-Dec.}) variants. \textbf{(b)} Alignment trajectories on GLM-4.5-Air verifiable instruction-following accuracy and pairwise UX win rate against \texttt{gemini-2.5-pro}.}
  \label{fig:overview}
\end{figure}

To preserve verifier priority across arbitrary pass rates without sacrificing preference resolution, GAIPO constrains auxiliary preference signals at the rollout level so that they modulate advantage magnitudes without reversing nonzero verifier-induced signs (Figure~\ref{fig:overview}a).

\begin{definition}[Rollout Advantage-Sign Invariance]
\label{def:sign_invariance}
Let $\hat{A}_i^{(v)} = (r_{i,v} - \mu_v)/(\sigma_v + \varepsilon)$ be the group-normalized primary verifier advantage of rollout $y_i$ ($i \in \{1,\dots,G\}$). On any group with $\sigma_v > 0$, a fused advantage $A_i = \mathcal{F}(\hat{A}_{1:G}^{(v)}, r_{1:G, p})_i$ satisfies \emph{Advantage-Sign Invariance} if for all $i \in \{1, \dots, G\}$:
\begin{equation}
  \hat{A}_i^{(v)} A_i \ge 0, \qquad \text{and} \qquad \hat{A}_i^{(v)} = 0 \implies A_i = 0.
  \label{eq:invariance_cond}
\end{equation}
\end{definition}

Under the unclipped surrogate gradient of Eq.~\eqref{eq:grpo_obj}, $\nabla_\theta \mathcal{J}(\theta) = \mathbb{E}[\frac{1}{G}\sum_{i=1}^G A_i \bar{\mathbf{s}}_i(\theta)]$ with sequence score vector $\bar{\mathbf{s}}_i(\theta) = \frac{1}{|y_i|}\sum_{t=1}^{|y_i|} w_{i,t}(\theta)\nabla_\theta \log \pi_\theta(y_{i,t} \mid x, y_{i,<t})$, letting $\mathbf{g}_i^{(v)} = \hat{A}_i^{(v)} \bar{\mathbf{s}}_i(\theta)$ and $\mathbf{g}_i = A_i \bar{\mathbf{s}}_i(\theta)$ denote the verifier-only and fused rollout gradient contributions yields an unconditional per-rollout directional guarantee:

\begin{proposition}[Rollout-Level Policy-Gradient Non-Reversal]
\label{prop:alignment}
For every rollout $y_i$ in a non-degenerate group ($\sigma_v > 0$), any advantage $A_i$ satisfying Definition~\ref{def:sign_invariance} guarantees $\langle \mathbf{g}_i^{(v)},\, \mathbf{g}_i \rangle = (\hat{A}_i^{(v)} A_i)\|\bar{\mathbf{s}}_i(\theta)\|_2^2 \ge 0$ and $\sum_{i=1}^G \hat{A}_i^{(v)} A_i \ge 0$. If $\mathrm{sign}(A_i) = \mathrm{sign}(\hat{A}_i^{(v)})$ whenever $\hat{A}_i^{(v)} \neq 0$, then $\langle \mathbf{g}_i^{(v)},\, \mathbf{g}_i \rangle > 0$ holds strictly whenever $\bar{\mathbf{s}}_i(\theta) \neq \mathbf{0}$ and $\hat{A}_i^{(v)} \neq 0$.
\end{proposition}
Importantly, Proposition~\ref{prop:alignment} characterizes a local, per-rollout directional property rather than a global group- or batch-gradient inequality: because rescaling advantage magnitudes (or zero-masking a subset of rollouts) alters relative weights across non-orthogonal score vectors $\{\bar{\mathbf{s}}_i(\theta)\}_{i=1}^G$, cross-rollout inner products $\langle \bar{\mathbf{s}}_i, \bar{\mathbf{s}}_j \rangle$ ($i \neq j$) can still yield $\langle \sum_{i=1}^G \mathbf{g}_i^{(v)}, \sum_{i=1}^G \mathbf{g}_i \rangle < 0$ when trajectory gradients are strongly correlated. Nevertheless, preventing per-rollout sign inversions removes direct opposing updates on individual samples, and bounding magnitude attenuation via Section~\ref{sec:bounded} further limits group-level reweighting distortion.

To instantiate GAIPO, we define the hard sign-invariance gate $\Pi_{\mathrm{inv}}$ and map raw PRM scores onto $[0, 1]$ within each group via range-guarded min-max scaling (with group spread $\Delta_p = \max_{1 \le k \le G} r_{k,p} - \min_{1 \le k \le G} r_{k,p}$ and small threshold $\tau_p > 0$):
\begin{equation}
  \Pi_{\mathrm{inv}}\!\left(\tilde{A}_i;\, \hat{A}_i^{(v)}\right) = \tilde{A}_i \cdot \mathbb{I}\!\left[\hat{A}_i^{(v)} \tilde{A}_i > 0\right], \qquad \tilde{r}_{i,p} = \begin{cases}
    \dfrac{r_{i,p} - \min_{1 \le k \le G} r_{k,p}}{\Delta_p}, & \text{if } \Delta_p > \tau_p, \\[7pt]
    0.5, & \text{if } \Delta_p \le \tau_p.
  \end{cases}
  \label{eq:hard_proj}
\end{equation}
Setting $\tilde{r}_{i,p} = 0.5$ whenever $\Delta_p \le \tau_p$ ensures that tied or near-constant PRM groups produce zero preference offset ($\tilde{r}_{i,p} - 0.5 = 0$ and $\hat{A}_i^{(p)} = 0$), gracefully recovering pure verifier advantages $\hat{A}_i^{(v)}$ rather than mapping tied scores to $\tilde{r}_{i,p} = 0$ and erasing small positive verifier margins. Building on $\tilde{r}_{i,p}$ and $\Pi_{\mathrm{inv}}$, we introduce two variants targeting different operating points on the accuracy--UX frontier. In \textbf{GAIPO-Add}, we add the centered min-max preference score directly to $\hat{A}_i^{(v)}$ without dividing by $\sigma_p$:
\begin{equation}
  \tilde{A}_i^{\mathrm{Add}} = \hat{A}_i^{(v)} + \alpha \left(\tilde{r}_{i,p} - 0.5\right), \qquad A_i^{\mathrm{GAIPO\text{-}Add}} = \Pi_{\mathrm{inv}}\!\left(\tilde{A}_i^{\mathrm{Add}};\, \hat{A}_i^{(v)}\right),
  \label{eq:gaipo_add}
\end{equation}
where $\alpha > 0$ (default $1.0$) bounds the preference offset to $[-\alpha/2, +\alpha/2]$ and avoids amplifying small PRM noise when $\sigma_p$ is small. Conversely, when stronger UX optimization is prioritized, \textbf{GAIPO-Decoupled} standardizes $\tilde{r}_{i,p}$ to unit group variance as in Eq.~\eqref{eq:gdpo}, $\tilde{A}_i^{\mathrm{Dec}} = w_v \hat{A}_i^{(v)} + w_p \hat{A}_i^{(p)}$, and keeps sign-conflicting rollouts zero-masked across batch-wise normalization:
\begin{equation}
  A_i^{\mathrm{GAIPO\text{-}Dec}} = \begin{cases}
    0, & \text{if } \hat{A}_i^{(v)} \tilde{A}_i^{\mathrm{Dec}} \le 0, \\[4pt]
    \Pi_{\mathrm{inv}}\!\left(\mathrm{BN}(\tilde{A}^{\mathrm{Dec}})_i;\, \hat{A}_i^{(v)}\right), & \text{otherwise},
  \end{cases}
  \label{eq:gaipo_dec}
\end{equation}
preventing batch-mean subtraction in $\mathrm{BN}$ from shifting zero-masked rollouts to opposing signs. To further mitigate PRM length bias, $\tilde{r}_{i,p}$ can be paired with a Style-Control (SC) length penalty prior to advantage estimation.

\subsection{Practical Considerations}
\label{sec:bounded}
Hard zero-masking in Eq.~\eqref{eq:hard_proj} discards gradient signal on sign-conflicting boundary rollouts. To retain $100\%$ of non-tied rollouts with strict sign preservation, \textbf{GAIPO-Bounded} clips opposing preference contributions relative to $|\hat{A}_i^{(v)}|$ with budget $\beta \in [0, 1)$:
\begin{equation}
  \Delta_{i,\mathrm{clip}}^{(p)} = \begin{cases}
    \max\!\left(w_p \hat{A}_i^{(p)},\; -\beta w_v \big|\hat{A}_i^{(v)}\big|\right), & \text{if } \hat{A}_i^{(v)} > 0, \\[4pt]
    \min\!\left(w_p \hat{A}_i^{(p)},\; +\beta w_v \big|\hat{A}_i^{(v)}\big|\right), & \text{if } \hat{A}_i^{(v)} < 0, \\[4pt]
    0, & \text{if } \hat{A}_i^{(v)} = 0,
  \end{cases}
  \qquad \tilde{A}_i^{\mathrm{Bnd}} = w_v \hat{A}_i^{(v)} + \Delta_{i,\mathrm{clip}}^{(p)}.
  \label{eq:gaipo_bounded}
\end{equation}
For any $\beta \in [0, 1)$ and $\hat{A}_i^{(v)} \neq 0$, Eq.~\eqref{eq:gaipo_bounded} guarantees $\mathrm{sign}(\tilde{A}_i^{\mathrm{Bnd}}) = \mathrm{sign}(\hat{A}_i^{(v)})$ and $|\tilde{A}_i^{\mathrm{Bnd}}| \ge (1 - \beta) w_v |\hat{A}_i^{(v)}| > 0$, leaving aligned preference signals unclipped while bounding opposing reductions by $\beta$. Temporal trade-offs can also be controlled via an alternating schedule applying verifier-only updates on $K-1$ of every $K$ steps and GAIPO updates on every $K$-th step.

For degenerate prompt groups where all $G$ rollouts tie on the discrete verifier ($\sigma_v = 0 \implies \hat{A}_i^{(v)} = 0$), naive dynamic group filtering rules \cite{yu2026dapo} can introduce bias in multi-reward settings: filtering by $\mathrm{std}(0.8 r_v + 0.2 r_p) < \tau$ drops more informative boundary groups than range filtering ($\max_i r_i - \min_i r_i < \tau$), while joint thresholds ($\sigma_v \ge \tau$ and $\sigma_p \ge \tau$) discard mastered prompts ($r_{i,v} \equiv 1$) despite meaningful UX variation. We therefore filter by primary verifier spread ($\sigma_v < 0.02$) on strict constraint-following tasks, while noting that open-ended alignment can asymmetrically retain PRM advantages on all-pass groups ($r_{i,v} \equiv 1$) and discard all-fail groups ($r_{i,v} \equiv 0$). Compared with concurrent priority-aware RLVR methods that bound binary-verifier advantages and zero all tied groups \cite{seth2026sign} or attenuate conflicts prior to centering \cite{yuan2026priority}, GAIPO characterizes pass-rate-driven margin shrinkage (Eq.~\ref{eq:pass_rate_margin}), handles multi-level rubrics, preserves sign consistency across batch normalization, and unifies coupled and decoupled regimes.

\section{Experiments}
\label{sec:experiments}

\subsection{Experimental Setup}
We conduct controlled mixed-reward post-training experiments on an SFT-initialized GLM-4.5-Air model and validate cross-architecture generalization on Qwen3-32B. All policies are optimized using GRPO-style updates with global batch size $256$, mini-batch size $32$, group size $G = 8$ rollouts per prompt, constant learning rate $1\times 10^{-6}$ (AdamW, $\beta_1 = 0.9, \beta_2 = 0.95$), maximum prompt length $8{,}192$, and maximum generation length $12{,}288$ tokens for up to $140$ steps. Training prompts span five instruction-following RL datasets covering explicit constraint satisfaction and open-ended arena corner cases, with each rollout scored jointly by a programmatic instruction-following verifier ($r_v$) and a learned PRM ($r_p$).

Model checkpoints are evaluated along two complementary dimensions. Objective constraint adherence is measured across five verifiable instruction-following benchmarks---\emph{LiveBench} (instruction-following split) \cite{white2025livebench}, \emph{Multi-IF} \cite{he2024multi}, \emph{IFEval} \cite{zhou2023instruction}, \emph{Letter Swap}, and \emph{Arena General Corner Case}---reporting per-task accuracy and macro-average (\textbf{IF Avg.}). Generative user experience is evaluated via head-to-head pairwise comparison against \texttt{gemini-2.5-pro} judged by \texttt{gpt-4.1} over $N = 250$ held-out prompts ($50$ per dataset), reporting Win/Draw/Loss counts ($W/D/L$), self win rate ($W/N$), and net win rate $(W - L)/N$.

\begin{table}[t]
  \centering
  \caption{Main comparison on GLM-4.5-Air mixed-reward post-training across five verifiable instruction-following benchmarks and pairwise UX evaluation against \texttt{gemini-2.5-pro} (judged by \texttt{gpt-4.1}, $N=250$). Because different aggregation schemes exhibit different long-horizon stability over the $140$-step run (e.g., unconstrained equal-priority fusion degrades rapidly after Step~80; Figure~\ref{fig:framework}), each method is reported at its best-performing checkpoint (\textbf{Step}). Best and second-best RL results are in \textbf{bold} and \underline{underlined}.}
  \label{tab:main_glm}
  \resizebox{\textwidth}{!}{%
  \begin{tabular}{lcccccccccc}
    \toprule
    \multirow{2}{*}{\textbf{Method}} & \multirow{2}{*}{\textbf{Step}} & \multicolumn{6}{c}{\textbf{Verifiable Instruction-Following Benchmarks}} & \multicolumn{3}{c}{\textbf{UX vs.\ Gemini-2.5-Pro}} \\
    \cmidrule(lr){3-8} \cmidrule(lr){9-11}
     & & \textbf{LiveBench} & \textbf{Multi-IF} & \textbf{IFEval} & \textbf{LetterSwap} & \textbf{CornerCase} & \textbf{IF Avg.} & \textbf{W / D / L} & \textbf{Win (\%)} & \textbf{Net (\%)} \\
    \midrule
    Warm-Start Policy & 0 & 75.17 & 73.32 & 86.32 & 5.00 & 31.92 & 54.35 & 66 / 5 / 179 & 26.4 & $-45.2$ \\
    Verifier-Only Baseline (GRPO) & 140 & \textbf{91.65} & 77.21 & \underline{90.02} & 70.00 & 65.61 & 78.90 & 23 / 20 / 207 & 9.2 & $-73.6$ \\
    Equal-Priority Decoupled \cite{liu2026gdpo} & 80 & 71.26 & 66.17 & 72.83 & 90.00 & 25.12 & 65.08 & 125 / 2 / 123 & \underline{50.0} & $+0.8$ \\
    \midrule
    GAIPO-Add (Sigmoid + Range) & 140 & 77.67 & 74.40 & 85.77 & 90.00 & \underline{77.19} & 81.01 & 50 / 22 / 178 & 20.0 & $-51.2$ \\
    \textbf{GAIPO-Add (Min-Max)} & 140 & \underline{90.14} & \textbf{81.92} & \textbf{90.76} & \underline{95.00} & \textbf{79.57} & \textbf{87.48} & 85 / 7 / 158 & 34.0 & $-29.2$ \\
    GAIPO-Decoupled (Sigmoid + Range) & 60 & 85.91 & 74.72 & 84.66 & 90.00 & 61.31 & 79.32 & 124 / 6 / 120 & 49.6 & \underline{$+1.6$} \\
    \textbf{GAIPO-Decoupled (Min-Max)} & 100 & 83.66 & 76.33 & 84.66 & 75.00 & 57.48 & 75.43 & 127 / 5 / 118 & \textbf{50.8} & \textbf{$+3.6$} \\
    GAIPO-Decoupled (Min-Max + SC) & 100 & 81.27 & \underline{77.87} & 87.25 & \textbf{100.00} & 62.67 & \underline{81.81} & 98 / 4 / 148 & 39.2 & $-20.0$ \\
    \bottomrule
  \end{tabular}%
  }
\end{table}

\subsection{Main Results}
\begin{figure}[t]
  \centering
  \includegraphics[width=\textwidth]{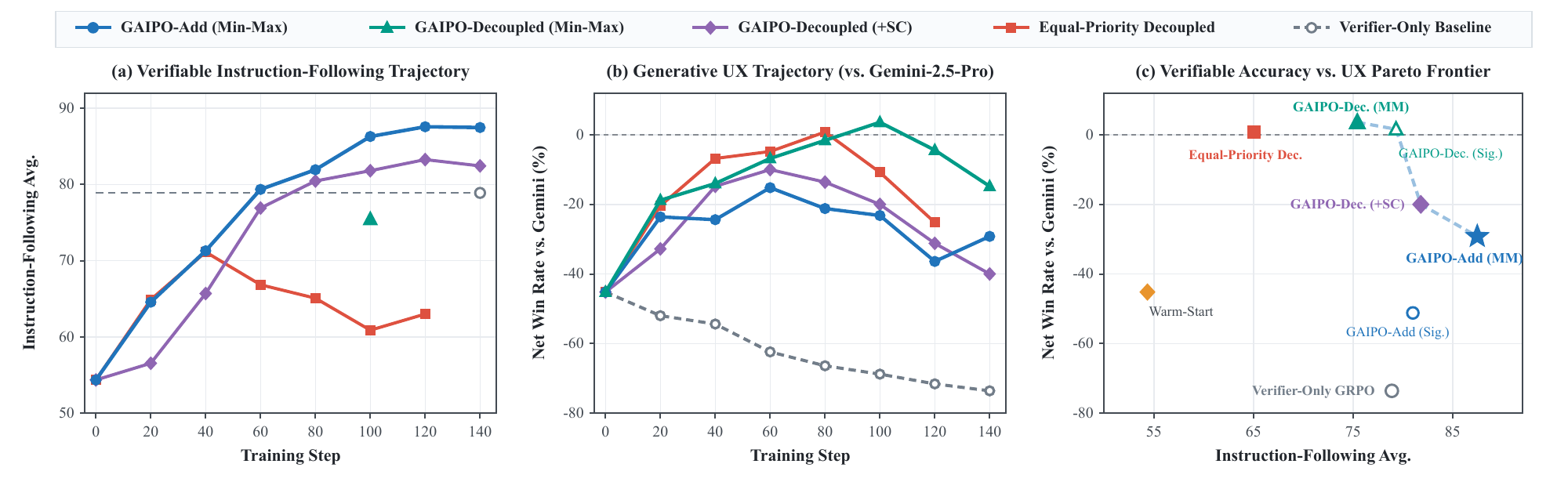}
  \caption{Training trajectories and Pareto trade-offs on GLM-4.5-Air mixed-reward alignment. \textbf{(a)} Verifiable instruction-following accuracy across evaluated checkpoints. \textbf{(b)} Pairwise UX net win rate $(W-L)/N$ against \texttt{gemini-2.5-pro}. \textbf{(c)} Trade-off frontier between verifiable accuracy and user experience across baselines and GAIPO variants.}
  \label{fig:dynamics}
\end{figure}

Table~\ref{tab:main_glm} and Figure~\ref{fig:dynamics} compare baselines and GAIPO variants across training steps. Note that evaluation steps in Table~\ref{tab:main_glm} differ across methods because each policy is selected at its best-performing checkpoint over the $140$-step horizon before any late-stage degradation. The two unconstrained baselines clearly illustrate the opposing failure modes of single-reward and equal-priority optimization. Training with \emph{Verifier-Only Baseline (GRPO)} through Step~140 raises IF Avg.\ from $54.35$ to $78.90$, yet steadily degrades generative UX, losing $17.2$ percentage points in win rate against \texttt{gemini-2.5-pro} ($26.4\% \to 9.2\%$, net $-73.6\%$) as responses become rigid and overly brief on open-ended prompts. Conversely, \emph{Equal-Priority Decoupled} peaks in UX win rate ($50.0\%$) at Step~80, after which it collapses rapidly by catering to superficial PRM preferences while abandoning verifiable correctness (as shown in Figure~\ref{fig:framework} and Figure~\ref{fig:dynamics}a): IF Avg.\ peaks early at $71.14$ (Step~40), drops to $65.08$ at Step~80, and falls further to $60.88$ at Step~100, with CornerCase accuracy plunging from $53.03$ (Step~40) to $25.12$ (Step~80) and $11.89$ (Step~120).

Enforcing advantage-sign invariance under coupled min-max shaping resolves this conflict with strong long-horizon stability. \emph{GAIPO-Add (Min-Max)} achieves the highest verifiable accuracy among all methods---\textbf{87.48} IF Avg.\ at Step~140 (peaking at \textbf{87.58} at Step~120)---outperforming Verifier-Only GRPO by \textbf{$+8.58$ points} and Equal-Priority Decoupled by \textbf{$+22.40$ points}, while simultaneously improving net UX win rate by \textbf{$+44.4$ percentage points} over Verifier-Only GRPO ($-73.6\% \to -29.2\%$, with self win rate increasing from $9.2\%$ to $34.0\%$ and reaching $41.2\%$ at Step~60). In addition, \emph{GAIPO-Add} naturally moderates output length, reducing mean response length at Step~140 from $2{,}109.8$ tokens (Verifier-Only) to $1{,}827.8$ tokens. Comparing \emph{GAIPO-Add (Min-Max)} against \emph{GAIPO-Add (Sigmoid + Range)} ($87.48$ vs.\ $81.01$ IF Avg.; $34.0\%$ vs.\ $20.0\%$ win rate) further confirms that group min-max scaling avoids the vanishing preference spread caused by sigmoid saturation ($\bar{\sigma}_{\mathrm{sig}} = 0.0246$ vs.\ $\bar{\sigma}_{\mathrm{mm}} = 0.3195$).

Combining decoupled normalization with sign invariance shifts optimization along the upper-right Pareto frontier toward generative quality (Figure~\ref{fig:dynamics}c). At Step~100, \emph{GAIPO-Decoupled (Min-Max)} attains a \textbf{50.8\% win rate} against $47.2\%$ for \texttt{gemini-2.5-pro} (\textbf{$+3.6\%$ net win rate}, $127/5/118$), while maintaining $+10.35$ points higher IF Avg.\ than unconstrained equal-priority fusion ($75.43$ vs.\ $65.08$). Because unit-variance preference scaling continues to emphasize stylistic differences at high pass rates, decoupled variants benefit from early stopping around Step~80--100. Adding the Style-Control length penalty (\emph{GAIPO-Decoupled + SC}) further reduces preference length bias---shortening mean output length from $2{,}109.8$ to $1{,}472.4$ tokens at Step~100 ($1{,}214.9$ at Step~120; Figure~\ref{fig:telemetry}b) and raising IF Avg.\ from $75.43$ to $81.81$ ($83.27$ at Step~120)---with a moderate trade-off in arena win rate ($39.2\%$ vs.\ $50.8\%$).

\subsection{Ablation and Analysis}
\label{sec:rollout_analysis}

\begin{table}[t]
  \centering
  \caption{Cross-architecture evaluation on Qwen3-32B ($140$ steps, using sigmoid-scaled PRM scores in \emph{GAIPO-Add}) across the five instruction-following benchmarks and pairwise loss rate against \texttt{gemini-2.5-pro} (lower loss rate indicates better UX quality).}
  \label{tab:qwen32b}
  \resizebox{\textwidth}{!}{%
  \begin{tabular}{lccccccc}
    \toprule
    \textbf{Qwen3-32B Configuration} & \textbf{LiveBench} & \textbf{Multi-IF} & \textbf{IFEval} & \textbf{LetterSwap} & \textbf{CornerCase} & \textbf{IF Avg.} & \textbf{Gemini Loss ($\downarrow$)} \\
    \midrule
    Warm-Start Policy (Step 0) & 74.94 & 80.11 & 90.57 & 5.00 & 31.43 & 56.41 & 76.0\% \\
    Verifier-Only GRPO (Step 140) & \textbf{95.30} & 87.28 & \textbf{95.38} & \textbf{100.00} & 87.30 & \textbf{93.05} & 82.4\% \\
    \midrule
    GAIPO-Add (Sigmoid, No Group Filter) & 94.35 & 87.35 & 95.01 & 95.00 & \textbf{88.98} & 92.14 & \textbf{72.8\%} \\
    GAIPO-Add (Sigmoid + Composite Std Filter) & 92.01 & 86.89 & 95.01 & 95.00 & 83.92 & 90.57 & 76.0\% \\
    GAIPO-Add (Sigmoid + Range Filter) & 93.32 & \textbf{87.77} & 94.82 & 95.00 & 87.43 & 91.67 & 73.6\% \\
    \bottomrule
  \end{tabular}%
  }
\end{table}

Table~\ref{tab:qwen32b} evaluates cross-architecture generalization on Qwen3-32B over $140$ training steps using sigmoid-scaled PRM scores. Mirroring the GLM-4.5-Air trends, Verifier-Only GRPO raises Qwen3-32B IF Avg.\ from $56.41$ to $93.05$ but increases pairwise loss rate against \texttt{gemini-2.5-pro} from $76.0\%$ to $82.4\%$ (self win rate dropping from $22.4\%$ to $10.8\%$). \emph{GAIPO-Add} preserves near-ceiling instruction-following accuracy ($92.14$ IF Avg., improving CornerCase from $87.30$ to $88.98$) while reducing Gemini loss rate by \textbf{$9.6$ percentage points} ($82.4\% \to 72.8\%$, peaking at $26.4\%$ self win rate at Step~60). Comparing group filtering strategies on Qwen3-32B also confirms that range-based filtering ($\max - \min < 0.1$) consistently outperforms composite standard-deviation filtering ($\mathrm{std} < 0.1$) on both IF Avg.\ ($91.67$ vs.\ $90.57$) and Gemini loss rate ($73.6\%$ vs.\ $76.0\%$).

\begin{figure}[t]
  \centering
  \includegraphics[width=0.88\textwidth]{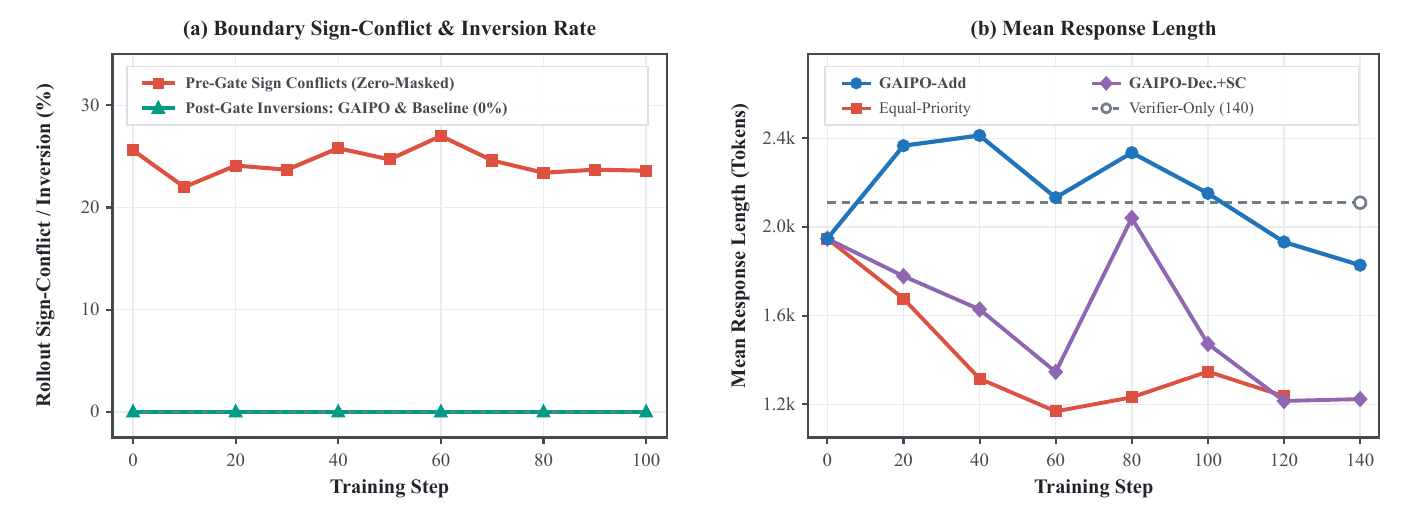}
  \caption{Rollout sign-conflict and length dynamics on GLM-4.5-Air mixed-reward post-training. \textbf{(a)} Pre-gate sign-conflict rate ($\hat{A}_i^{(v)} \tilde{A}_i^{\mathrm{Dec}} < 0$, zero-masked under decoupled fusion) versus the $0\%$ post-gate sign-inversion rate ($\hat{A}_i^{(v)} A_i < 0$) enforced by GAIPO, matching the Verifier-Only baseline. \textbf{(b)} Mean response length across training steps under different fusion and length-control settings.}
  \label{fig:telemetry}
\end{figure}

Finally, Figure~\ref{fig:telemetry} examines rollout-level sign-conflict frequency and response length dynamics during GLM-4.5-Air post-training. Under equal-weight decoupled fusion, $22.0\%$--$27.0\%$ of post-filter rollouts exhibit pre-gate sign disagreement ($\hat{A}_i^{(v)} \tilde{A}_i^{\mathrm{Dec}} < 0$) across Steps~0--100 ($25.6\%$ at Step~0, $24.7\%$ at Step~50, and $23.6\%$ at Step~100; Figure~\ref{fig:telemetry}a); GAIPO intercepts and zero-masks these conflicting updates to maintain a $0\%$ effective sign-inversion rate matching the Verifier-Only baseline. These conflicting rollouts correspond precisely to boundary samples---valid responses with plain phrasing ($\hat{A}_i^{(v)} > 0, \hat{A}_i^{(p)} < 0$) and fluent responses that violate explicit constraints ($\hat{A}_i^{(v)} < 0, \hat{A}_i^{(p)} > 0$)---explaining why unconstrained equal-priority fusion suffers rapid verifier degradation while motivating our soft $\beta$-bounded extension (Eq.~\ref{eq:gaipo_bounded}) to preserve gradient utilization on boundary samples. Meanwhile, tracking response lengths across steps (Figure~\ref{fig:telemetry}b) shows that while coupled \emph{GAIPO-Add} maintains fuller responses ($1{,}827.8$--$2{,}413.1$ tokens) slightly below the Verifier-Only baseline ($2{,}109.8$ tokens at Step~140), incorporating the Style-Control penalty in \emph{GAIPO-Decoupled + SC} curbs verbosity over training ($1{,}947.4 \to 1{,}223.4$ tokens) while sustaining strong verifiable accuracy.

\section{Conclusion}
We presented Group Advantage-Invariance Policy Optimization (GAIPO), a hierarchical credit-assignment algorithm for combining discrete verifiable rewards with continuous preference reward models in group-relative RL post-training. By distinguishing variance dominance from rollout-level sign inversion and showing how rising pass rates shrink positive verifier advantage margins during training, GAIPO enforces rollout-level advantage-sign invariance so continuous preference supervision refines generation quality without reversing verifier-induced updates. Controlled evaluations across coupled additive and decoupled formulations on GLM-4.5-Air and Qwen3-32B demonstrate that GAIPO substantially mitigates verifiable reward suppression and improves the trade-off between objective instruction-following accuracy and human-preference UX win rates.

\section*{Limitations}
The experiments in this report were completed in early 2026 using an internal commercial post-training dataset, with public release deferred until now due to internal release constraints. Although the training prompts are proprietary, all baselines and GAIPO variants were trained and evaluated under identical datasets, reward models, and hyperparameters to ensure a fair and strictly controlled comparison. We plan to supplement this manuscript with additional evaluations on public open-source training datasets and newer backbone models, as well as empirical studies of soft $\beta$-bounded clipping across broader reasoning and coding tasks, in an upcoming revision.

\bibliographystyle{unsrtnat}
\bibliography{references}

\end{document}